\documentclass[conference]{IEEEtran}
\IEEEoverridecommandlockouts
\usepackage[scheme=plain]{ctex}
\usepackage{cite}
\usepackage{amsmath,amssymb,amsfonts}
\usepackage{algorithmic}
\usepackage{graphicx}
\usepackage{textcomp}
\usepackage{circledsteps}
\usepackage{xcolor}
\usepackage{url}
\def\BibTeX{{\rm B\kern-.05em{\sc i\kern-.025em b}\kern-.08em
    T\kern-.1667em\lower.7ex\hbox{E}\kern-.125emX}}

\usepackage{booktabs}  
\usepackage{tabularx}  
\usepackage{array}
\usepackage{booktabs}
\usepackage{longtable}
\usepackage{multirow}
\usepackage{array}
\usepackage{booktabs}
\usepackage{makecell}
\usepackage{ragged2e}
\usepackage{enumitem}

\renewcommand{\arraystretch}{1.35}
\newcolumntype{L}[1]{>{\RaggedRight\arraybackslash}p{#1}}

\newcolumntype{Y}{>{\raggedright\arraybackslash}X}

\newcommand{\modelname}{CRRBench}

\newcommand{\ICDEauthorcell}[2]{%
  \begin{minipage}[t]{0.31\textwidth}
    \centering
    \normalfont\normalsize #1\par
    \vspace{3pt}
    \normalfont\small #2\par
  \end{minipage}%
}

\renewcommand{\footnoterule}{%
  \kern -3pt
  \hrule width 0.4\columnwidth height 0.4pt
  \kern 2.6pt
}

\IEEEoverridecommandlockouts

\begin{document}
\bstctlcite{IEEEexample:BSTcontrol}

\title{\modelname{}: Benchmarking LLMs on Rule-Conditioned Contract Risk Review}


\author{%
  \begin{tabular}{@{}c@{\hspace{0.02\textwidth}}c@{\hspace{0.02\textwidth}}c@{}}

    \ICDEauthorcell{Yu Li\textsuperscript{*}}{%
      \textit{School of Computer Science}\\
      \textit{Hangzhou Dianzi University}\\
      Hangzhou, China\\
      liyucomp@hdu.edu.cn
    }
    &
    \ICDEauthorcell{Zhao Zhang\textsuperscript{*}}{%
      \textit{Alibaba Group}\\
      Hangzhou, China\\
      zz334647@alibaba-inc.com
    }
    &
    \ICDEauthorcell{Juncheng Zhou}{%
      \textit{School of Computer Science}\\
      \textit{Hangzhou Dianzi University}\\
      Hangzhou, China\\
      zhoujuncheng@hdu.edu.cn
    }
    \\[1.5em]

    \ICDEauthorcell{Zulong Chen\textsuperscript{\textdagger}}{%
      \textit{Alibaba Group}\\
      Hangzhou, China\\
      zulong.czl@alibaba-inc.com
    }
    &
    \ICDEauthorcell{Yuyu Yin\textsuperscript{\textdagger}}{%
      \textit{School of Computer Science}\\
      \textit{Hangzhou Dianzi University}\\
      Hangzhou, China\\
      yinyuyu@hdu.edu.cn
    }
    &
    \ICDEauthorcell{Yan Zen}{%
      \textit{School of Computer Science}\\
      \textit{Hangzhou Dianzi University}\\
      Hangzhou, China\\
      yz@hdu.edu.cn
    }
    \\[1.5em]

    \ICDEauthorcell{Chuanfei Xu}{%
      \textit{Guangdong Laboratory of}\\
      \textit{Artificial Intelligence}\\
      \textit{and Digital Economy (SZ)}\\
      Shenzhen, China\\
      xuchuanfei@gml.ac.cn
    }
    &
    \ICDEauthorcell{Jia Xu}{%
      \textit{School of Cyberspace Security}\\
      \textit{Guangzhou University}\\
      Guangzhou, China\\
      xujia@gzhu.edu.cn
    }
    &
    \ICDEauthorcell{Tsz Nam Chan}{%
      \textit{College of Computer Science}\\
      \textit{and Software Engineering}\\
      \textit{Shenzhen University}\\
      Shenzhen, China\\
      edisonchan@szu.edu.cn
    }

  \end{tabular}%
  \thanks{%
    \textsuperscript{*}Yu Li and Zhao Zhang contributed equally to this work.
  }%
  \thanks{%
    \textsuperscript{\textdagger}Zulong Chen and Yuyu Yin are the corresponding authors.
  }%
}

\maketitle

\begin{abstract}
Enterprise contract review requires benchmarks built from complete contracts paired with explicit rules and review perspectives, where both missed risks and unsupported alerts matter. Existing contract benchmarks provide limited assessment of whether large language models (LLMs) correctly apply rule scope, risk conditions, and exemptions. We introduce CRRBench, a benchmark for rule-conditioned contract risk review based on real executed business contracts and structured review rules. Its construction pipeline combines multi-model screening, re-checking, hierarchical voting, targeted human verification, and sampled audits of default no-risk labels. CRRBench contains 25,200 contract–rule pairs from 1,260 contracts and 20 review rules, supporting overall model comparison and rule-level diagnosis. Evaluation shows that current LLMs frequently over-alert and perform inconsistently across rules, often misapplying rule scope, risk conditions, or exemptions. These findings highlight the challenges of reliable rule-conditioned contract review.
\end{abstract}

\begin{IEEEkeywords}
Contract Review, Rule-Guided Reasoning, Model-Assisted Annotation, Large Language Model Benchmarking%
\end{IEEEkeywords}

\section{Introduction}

\begin{figure*}[t]
	\centering
	\includegraphics[width=0.9\textwidth]{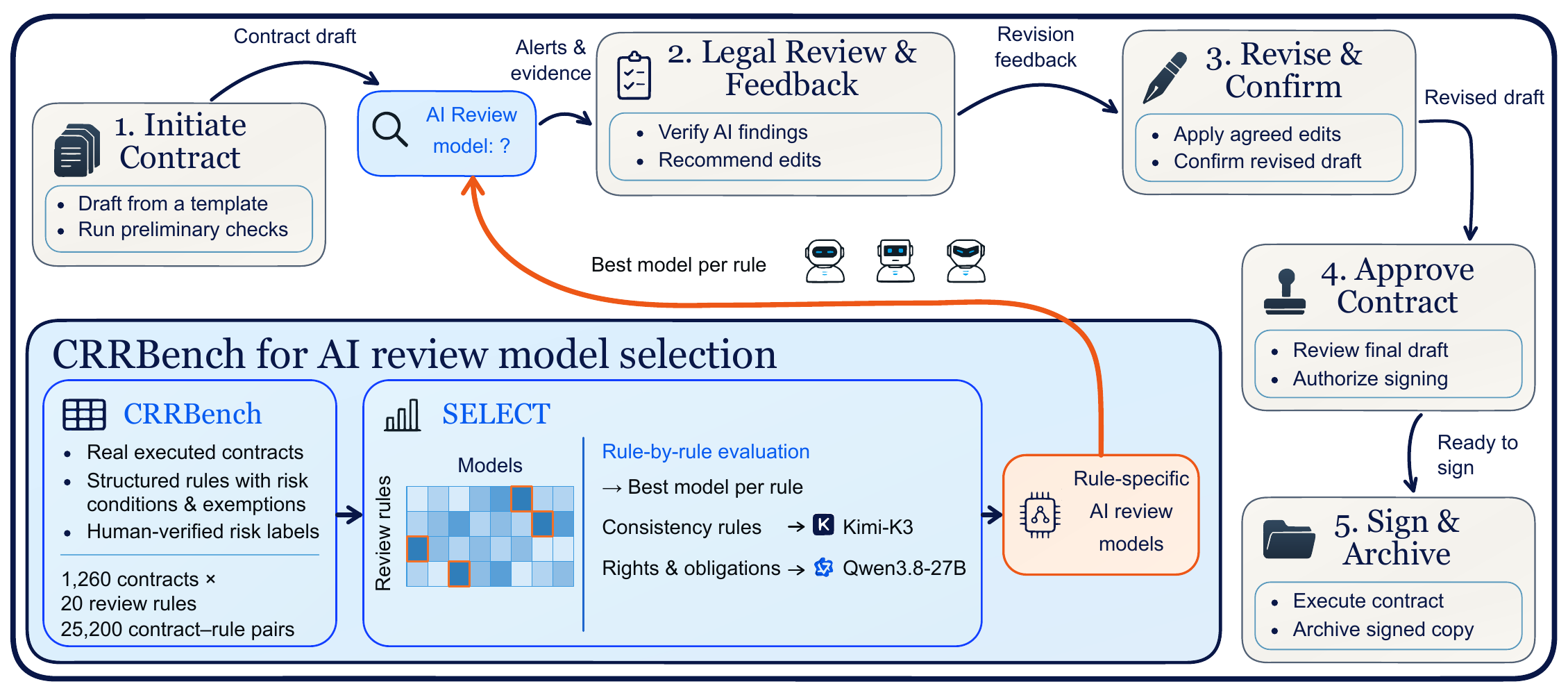}
	\caption{Enterprise contract review workflow and the use of CRRBench to select models for individual review rules.}
	\label{fig:enterprise-workflow}
\end{figure*}

At companies like Alibaba, contract review follows the workflow illustrated in Fig.~\ref{fig:enterprise-workflow}: business teams prepare drafts from templates and perform preliminary checks; an AI system reviews each complete contract against internal rules and returns risk decisions with supporting evidence; legal reviewers verify these findings and guide revision before approval and signing. The quality of AI review directly affects this process. Missed risks may pass to later stages, while unsupported alerts increase the verification burden on legal teams. A high-quality benchmark is therefore needed to assess whether models can apply review rules reliably and to reveal which requirements they handle well or poorly.

Existing contract benchmarks assess important capabilities, including clause extraction, document-level inference, statutory or consistency-based review, and contract workflow execution ~\cite{lin2025zendb,shankar2025docetl,patel2025lotus,cuad,contractnli,maud,contracteval,provbench}. However, they do not directly evaluate whether a model can apply an explicit enterprise review rule to a complete contract from a specified party's perspective, including the rule's scope, risk conditions, and exemptions. Playbook-based benchmarks are closer to this setting, but rely on synthetic materials or cover a limited number of tasks~\cite{contracteval,provbench}. Building a benchmark for this task presents two challenges: obtaining realistic contract–rule judgments at scale is costly, and model-assisted annotation can introduce systematic errors~\cite{contractscrub,redlinebench,harveylab}.


We introduce \modelname{}\footnote{The benchmark is publicly available at \url{https://github.com/TimeOverflow/CRRBench}.} to address these limitations. Each evaluation instance pairs a complete executed business contract with a structured review rule and a reviewed party, requiring a model to make a risk decision and provide its rationale and supporting passages. This design tests rule application in a realistic context and supports comparisons on identical instances, including diagnosis by individual rule. 

\modelname{} pairs 1,260 real executed business contracts with 20 structured review rules, yielding 25,200 contract–rule pairs with binary reference labels. Given a complete contract, a rule, and the reviewed party, a model produces a risk decision, a review summary, and supporting passages. Evaluating all models on the same pairs under the same rules supports overall comparison and rule-specific diagnosis. To construct the reference labels, we combine rule preparation, screening by four LLMs, re-checking by three LLMs, hierarchical voting, and human verification (Fig.~\ref{fig:construction}). The pipeline selects 2,313 candidate pairs, or 9.18\% of all pairs, for human verification, which confirms 1,966 risks. A separate random check of 200 default no-risk labels finds no missed risk. Feedback from re-checking and human verification is then used to refine the rule specifications.

We evaluate eight LLMs on \modelname{} and find that all of them over-alert. Risk recall ranges from 66.58\% to 91.71\%, but risk precision is below 50\% for every model, and the best risk F1 is 59.00\%. Because 92.20\% of the pairs carry no risk, no model reaches the accuracy of a trivial classifier that always predicts no risk. Aggregate scores also hide large differences across rules. No single model is the best on every rule, so per-rule results can inform the choice of model for each review rule. Some weaknesses, however, are shared by all eight models. On invoice requirements, for example, risk F1 stays between 19.11\% and 22.69\% for every model. Model performance is also sensitive to the rule specification. The refined rules raise the risk F1 of all eight models by 3.85 to 11.67 percentage points, mainly by suppressing false alerts at some cost in recall. Case studies of false alerts suggest that models cite the clause that decides the case but then misapply the rule, by applying it outside its scope, loosening a risk condition, or missing an exemption.

Our contributions are as follows.
\begin{itemize}[leftmargin=*,itemsep=1pt,topsep=2pt]
\item
We formulate rule-conditioned contract risk review as a benchmark task over complete contracts and introduce \modelname{} for consistent model comparison and rule-level diagnosis.
\item 
We present a model-assisted construction pipeline that combines multi-model assessment with targeted human verification and auditing.
\item 
We provide an empirical study of LLM performance, rule-specific failure patterns, and the effect of rule refinement, demonstrating the remaining challenges in applying enterprise review rules reliably.
\end{itemize}

\section{Related Work}

\subsection{LLMs for Legal and Contract Review}
Legal NLP has moved from pretrained encoders such as LEGAL-BERT~\cite{legalbert} to legal LLMs adapted through continued pretraining, instruction tuning, and retrieval~\cite{lawllm,saullm}. In parallel, data engineering research has developed explainable frameworks for legal judgment prediction~\cite{yue2024circumstance} and legal case matching~\cite{sun2024legalmatch}, while recent legal agents handle custody and fund-services contracts~\cite{law}, question answering over long agreements~\cite{pakton}, and contract revision~\cite{rcbsf}. Legal evaluation spans standardized legal language understanding in LexGLUE \cite{chalkidis2022lexglue}, diverse forms of legal reasoning in LegalBench \cite{guha2023legalbench}, and legal knowledge and its application in Chinese legal tasks in LawBench \cite{fei2024lawbench}. \modelname{} focuses on whether general-purpose LLMs correctly apply explicit enterprise review rules to complete contracts from a specified party's perspective.

\subsection{Benchmarks for Contract Understanding and Review}
Most contract benchmarks test whether a model can find or interpret the right text. CUAD targets clause extraction~\cite{cuad}, ContractNLI document-level inference with evidence spans~\cite{contractnli}, and MAUD merger deal points~\cite{maud}. ContractEval extends clause-level risk identification to complete contracts~\cite{contracteval}. ProvBench and ACORD frame the problem as retrieval, of statutory provisions for review and of precedent clauses for drafting~\cite{provbench,acord}, while ContractScrub checks whether a contract is internally consistent~\cite{contractscrub}. Their criteria are clause categories, statutes, or predefined checks rather than structured rules with ordered decision steps and exemptions, and some use synthetic contracts or injected errors.

Playbook-based benchmarks come closest to enterprise review. RedlineBench evaluates playbook-guided redlining~\cite{redlinebench}, and Harvey LAB covers broader in-house contracting workflows~\cite{harveylab}, but both are built on synthetic materials, with 140 and 500 tasks, respectively. \modelname{} uses 1,260 complete executed contracts whose issues occur naturally. For each contract--rule pair under a given review stance, a correct judgment depends on whether the rule applies, whether a risk condition holds, and whether an exemption overrides it. The stance matters because a clause can bind the two parties differently.

Instruction-following benchmarks such as FollowBench~\cite{jiang2024followbench} and recent LLM-powered unstructured document processing systems provide complementary perspectives. In data management, Evaporate~\cite{arora2023evaporate} and ZenDB~\cite{lin2025zendb} extract structured views and execute queries over heterogeneous or templatized document collections, while LOTUS~\cite{patel2025lotus}, DocETL~\cite{shankar2025docetl}, and task cascades~\cite{shankar2026cascades} optimize declarative semantic operators and agentic pipelines over complex documents. In \modelname{}, compliance requires interpreting a review rule against contract evidence, including its applicability conditions, risk conditions, and exemptions.

\subsection{Model-Assisted Annotation and Fine-Grained Analysis}
Prior studies demonstrate the potential of LLMs for text annotation, data wrangling, and error detection~\cite{annollm,narayan2022wrangle,ni2025zeroed}, building on crowdsourced data management and human-in-the-loop error detection~\cite{li2016crowdsourced,mahdavi2019raha}. In multi-source labeling and classification, aggregating heterogeneous annotators or selecting ensembles of LLMs outperforms single-source decisions~\cite{zheng2017truth,zhang2023hierarchical,huang2025thriftllm}. However, model judgments and human--model interaction can introduce systematic biases \cite{humanloop,judgebias}. Self-Refine improves generated outputs through iterative feedback and revision \cite{madaan2023selfrefine}, whereas studies of intrinsic self-correction identify limitations in correcting reasoning errors without external feedback \cite{huang2024selfcorrect}. These findings motivate distinguishing model-generated reassessment from human verification, as well as auditing benchmark labels with multi-agent weak supervision~\cite{zhou2026salus}, when constructing reference labels. \modelname{} therefore votes across screening and re-checking models, verifies only the selected candidates by hand, and audits a random sample of default no-risk labels. For analysis, long inputs can hide relevant information from models~\cite{lostmiddle}, while HELM evaluates language models across multiple scenarios and metrics \cite{liang2023helm}. \modelname{} reports per-rule scores, and its case studies use cited clauses and rationales to separate failures to locate evidence from failures to apply the rule.

\section{The \modelname{} Benchmark}\label{sec:construction}

\modelname{} is built from executed business contracts, explicitly specified review rules, and a model-assisted annotation pipeline with targeted human verification.

\subsection{Benchmark Description}\label{sec:rule-task}
\modelname{} is a rule-level benchmark for contract risk review. It pairs 1,260 business contracts with 20 structured review rules, yielding 25,200 contract--rule pairs, each with a binary reference label. For each pair, a model must decide whether the contract presents a risk under the rule, that is, whether it fails to satisfy the rule from the standpoint of the reviewed party.

\noindent\textbf{Metadata.} Each evaluation unit is a triple $(C,r,s)$ with a reference label $y\in\{0,1\}$. The contract $C$ is the full text of a business contract and is assigned to one of eight business-subject categories. The review rule $r$ is a structured specification of its scope, key terms, ordered decision steps, risk conditions, and exemptions. Each rule belongs to a review category, form or substance, and to a finer-grained subcategory. Form rules can be checked from surface features of the text, such as typographical errors, clause numbering, and monetary amounts, whereas substance rules require understanding the transaction and its terms, such as assignment and liability for breach. The review stance $s$ designates the \emph{reviewed party}, i.e., the contracting party whose interests the review protects, and all other parties are \emph{counterparties}. The stance is part of the input because, in practice, a legal team knows which party it represents and applies exemptions accordingly. Several rules state their exemptions relative to the reviewed party (e.g., E1 and E3 in Table~\ref{tab:rule-preparation-example}), so without $s$ a model cannot determine which exemption applies. The stance names only the reviewed party, and relationships between the parties, such as whether they are affiliates, must be inferred from the contract. The reference label $y$ indicates whether a risk exists under $r$ and $s$, and every risk label is confirmed by human verification.

\noindent\textbf{Supported tasks.} The benchmark supports rule-level risk detection. Given $(C,r,s)$, a model produces $f(C,r,s)=(\hat y,a,E)$, where $\hat y\in\{0,1\}$ denotes \emph{no risk} or \emph{risk} under the given rule and stance, $a$ is a review summary that explains whether and how the contract satisfies the conditions of the rule, and $E$ is the set of verbatim contract passages that support the decision. A risk label means that the contract does not satisfy the rule. It does not mean that the contract is invalid or will lead to a dispute. Quantitative evaluation compares $\hat y$ with $y$ and reports precision, recall, and F1 with \emph{risk} as the positive class, whereas $a$ and $E$ support qualitative error analysis.

\begin{figure*}[t]
	\centering
	\includegraphics[width=\textwidth]{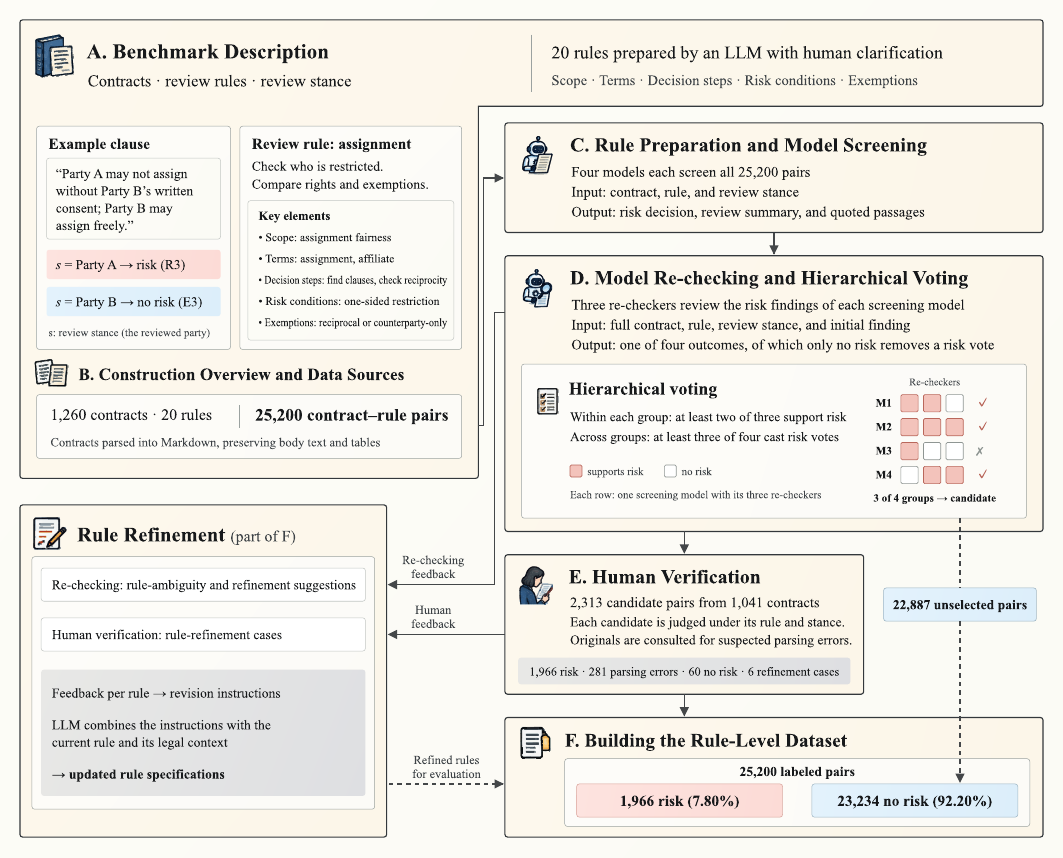}
	\caption{Construction pipeline of \modelname{} with the number of contract--rule pairs at each stage.}
	\label{fig:construction}
\end{figure*}

\subsection{Construction Overview and Data Sources}\label{sec:data-processing}
Fig.~\ref{fig:construction} shows how \modelname{} turns raw contracts into reference labels, together with the number of contract--rule pairs at each stage. The pipeline starts from 1,260 business contracts. All of them were executed after passing the organization's legal review, which did not apply the 20 rules used in this benchmark. Each original document is parsed into Markdown that preserves the body text and tables, and suspected parsing errors are checked against the original file. Most of the risks that remain in these contracts concern imprecise or non-standard drafting, and form rules account for 71.57\% of the risk labels.

To characterize coverage, we group the contracts into eight categories by business subject (Table~\ref{tab:contract-scenario-counts}). The categories describe the transaction context and are not risk labels.

\begin{table}[t]
\centering
\small
\renewcommand{\arraystretch}{1.1}
\caption{Distribution of the 1,260 contracts by business subject.}
\label{tab:contract-scenario-counts}
\begin{tabular}{@{}lrr@{}}
\toprule
Scenario & Contracts & Share (\%) \\
\midrule
Services and engineering & 248 & 19.68 \\
Advertising and marketing & 211 & 16.75 \\
Technology and intellectual property & 192 & 15.24 \\
Platform and channel partnerships & 191 & 15.16 \\
Real estate and premises use & 153 & 12.14 \\
Special-purpose agreements and other & 129 & 10.24 \\
Finance and asset transactions & 78 & 6.19 \\
Goods and equipment transactions & 58 & 4.60 \\

\midrule
Total & 1,260 & 100.00 \\
\bottomrule
\end{tabular}
\end{table}

\begin{table*}[!t]
\centering
\caption{Preparation of the assignment rule. Human clarification
separates unilateral restrictions from reciprocal arrangements.}
\label{tab:rule-preparation-example}
\begingroup
\small
\setlength{\tabcolsep}{5pt}
\renewcommand{\arraystretch}{1.04}

\begin{tabularx}{\textwidth}{
    @{}>{\raggedright\arraybackslash}X
       >{\raggedright\arraybackslash}X@{}
}
\toprule

\multicolumn{2}{@{}l@{}}{
    \textbf{Notation:}
    $P$: reviewed party designated by the review stance $s$. $Q$: counterparty.
} \\

\midrule

\textbf{(a) Original rule}
&
\textbf{(b) Human clarification}
\\

No assignment clause: no risk. Otherwise, flag terms adverse to $P$;
report no risk for other terms.
Listed adverse cases: $P$ is prohibited from assigning; or $Q$ may
assign without $P$'s written consent.
A favorable example is $P$'s assignment to any affiliate without
$Q$'s prior consent.
&
A prohibition is unfavorable when it \textbf{unilaterally} restricts $P$.
Requiring both parties to obtain the other's consent is
\textbf{reciprocal}, not risky under this rule.
Both reciprocal and $P$-favorable arrangements are acceptable;
terms need not exclusively favor $P$.
This resolves the overly restrictive reading of the original wording.
\\

\midrule

\multicolumn{2}{@{}l@{}}{
    \textbf{(c) Prepared rule}
} \\

\multicolumn{2}{@{}p{\textwidth}@{}}{%
    \textbf{Scope and terms.}
    Assess assignment fairness and protection of $P$.
    Assignment transfers rights, obligations, or contractual position
    to a third party under specified conditions.
    An affiliate is a company that directly or indirectly controls,
    is controlled by, or is under common control with the assigning party.
} \\

\addlinespace[2pt]

\multicolumn{2}{@{}p{\textwidth}@{}}{%
    \textbf{Procedure.}
    (1) Search the entire contract for assignment clauses;
    if none, report no risk.
    (2) Otherwise, assess reciprocity and favorability to $P$.
    A restriction on $P$ is insufficient by itself: only
    \textbf{asymmetry unfavorable to $P$} triggers an alert.
} \\

\addlinespace[3pt]

\textbf{Risk conditions (any)}
&
\textbf{Exemptions (any)}
\\

\textbf{R1.}
$P$ cannot assign its contractual rights and obligations;
$Q$ has no equivalent prohibition.
\par
\textbf{R2.}
$Q$ may assign without $P$'s written consent, while $P$ faces
stricter restrictions, e.g., a written-consent requirement.
\par
\textbf{R3.}
$P$ needs $Q$'s written consent to assign;
$Q$ needs no consent from $P$.
\par
\textbf{R4.}
For affiliate assignments, $P$ needs $Q$'s consent,
but $Q$ needs none from $P$.
&
\textbf{E1.}
$P$ may assign all or part of its contractual rights and obligations
to its affiliates without $Q$'s prior consent or written authorization.
\par
\textbf{E2.}
Reciprocal rights and restrictions: both need the other's written
consent; neither needs the other's consent; or neither needs
consent for affiliate assignments.
\par
\textbf{E3.}
Only $Q$ is restricted (e.g., by requiring $P$'s written consent),
while $P$ is unrestricted or less restricted.
\\

\bottomrule
\end{tabularx}
\endgroup
\end{table*}

\subsection{Rule Preparation and Model Screening}\label{sec:screening}
To reduce manual annotation effort, we use LLMs for initial screening. Because the quality of screening depends on how precisely the review requirements are expressed, we first prepare the 20 general-purpose review rules in a structured form and then apply each rule to every contract.

We treat rule preparation as an LLM generation task with human-in-the-loop domain feedback. Given the original review criteria, the relevant legal context, and human clarifications, the LLM produces a structured specification that defines the scope, key terms, and ordered decision steps of the rule. To avoid ambiguity, the specification distinguishes the reviewed party from the counterparty and lists risk conditions and exemptions separately.

Table~\ref{tab:rule-preparation-example} illustrates with the assignment rule how human clarification sharpens the decision boundary. The original rule lists a prohibition on assignment by the reviewed party as an unfavorable case. The clarification separates unilateral restrictions from reciprocal consent requirements, and the prepared rule encodes this distinction in its risk conditions and exemptions. The same structured format can also express review requirements beyond the 20 benchmark rules, such as the entrusted processing of personal information.

With the prepared rules, a screening model reviews each contract--rule pair given the full contract, the rule, and the review stance. Following the prompt in Table~\ref{tab:initial-screening-prompt}, it returns a binary risk decision, a review summary, and verbatim supporting passages. Risk findings proceed to re-checking, and no-risk decisions enter hierarchical voting directly. A no-risk output from a single model therefore does not by itself determine the reference label.

\noindent\textbf{Four-model screening.}
Four LLMs (GLM-5.2, Kimi-K3, Qwen3.7-Max, and Qwen3.8-Max) each screen all 25,200 contract--rule pairs. Panel~A of Table~\ref{tab:construction} reports their outputs before re-checking, voting, and human verification.

\begin{table*}[!t]
\centering
\caption{Prompt for initial screening of a contract--rule pair.}
\label{tab:initial-screening-prompt}
\begingroup
\fontsize{9}{10.5}\selectfont
\setlength{\tabcolsep}{5pt}
\setlength{\parindent}{0pt}
\setlength{\parskip}{0.8pt}
\renewcommand{\arraystretch}{1.04}

\begin{tabularx}{\textwidth}{
    @{}>{\raggedright\arraybackslash}X
       >{\raggedright\arraybackslash}X@{}
}
\toprule

\multicolumn{2}{@{}p{\textwidth}@{}}{%
    \textbf{Role and task.}
    Act as an experienced lawyer familiar with Chinese laws and
    regulations and skilled in contract review and revision.
    Assess the supplied contract's compliance, determine whether it
    presents a risk under the given review rule, and summarize
    the review result.
} \\

\midrule

\textbf{Inputs and review perspective}
&
\textbf{Requirements and output}
\\
\addlinespace[2pt]

\textbf{Contract}\par
\texttt{<contract>\{contract\_text\}</contract>}\par
\smallskip
\textbf{Review rule}\par
\texttt{<review\_rule>\{review\_rule\}</review\_rule>}\par
\smallskip
\textbf{Review perspective}\par
The reviewed party is \texttt{\{reviewed\_party\}}.
Review from its perspective and ensure the contract serves its
interests.\par
If unspecified, assume it is a company affiliated with [Organization];
it may be identified from its name or the contact person's
email-domain suffix.\par
If still unidentified, review from a neutral perspective.
&
\textbf{1.} Use only contract content; do not introduce information
absent from it.\par
\textbf{2.} Strictly apply the review rule's detailed provisions.\par
\textbf{3.} Summarize the reasons for the review result.\par
\textbf{4.} Derive the review result from that summary.\par
\textbf{5.} If citing the supplied contract, list the relied-upon
original passages at the end, matching the source exactly.
If no passages are quoted, output ``No quotation.''\par
\smallskip
\textbf{Output format}\par
[Review summary]: ***\par
[Review result]: Risk / No risk\par
[Quoted source text]: ***
\\

\bottomrule
\end{tabularx}
\endgroup
\end{table*}

\begin{table*}[!t]
\centering\footnotesize
\caption{Construction-stage outcomes. (A) Initial screening outputs on the 25,200 pairs. (B) Shares of each screening model's initial risk findings (rows) that each re-checker judges \emph{no risk upon reassessment} (No risk) or \emph{risk present but rule can be refined} (Refin.). (C) Human verification outcomes of the 2,313 candidates.}
\label{tab:construction}

\setlength{\tabcolsep}{3.5pt}
\renewcommand{\arraystretch}{1.1}
\hspace*{\fill}%
\begin{tabular}[t]{@{}lrrrr@{\hspace{10pt}}rrrrrr@{}}
\multicolumn{5}{c}{\textbf{A. Initial screening}} & \multicolumn{6}{c}{\textbf{B. Re-checking (\%)}}\\[2pt]
\toprule
\multirow{2}{*}[-0.4ex]{Model} & \multirow{2}{*}[-0.4ex]{Risk} & \multirow{2}{*}[-0.4ex]{\makecell[r]{No\\risk}} & \multirow{2}{*}[-0.4ex]{\makecell[r]{Unpar-\\seable}} & \multirow{2}{*}[-0.4ex]{\makecell[r]{Pair risk\\(\%)}} & \multicolumn{2}{c}{Kimi-K3} & \multicolumn{2}{c}{Qwen3.7-Max} & \multicolumn{2}{c}{Qwen3.8-Max}\\
\cmidrule(lr){6-7}\cmidrule(lr){8-9}\cmidrule(l){10-11}
 & & & & & No risk & Refin. & No risk & Refin. & No risk & Refin.\\
\midrule
GLM-5.2 & 6,054 & 19,140 & 6 & 24.02 & 24.73 & 21.90 & 69.57 & 0.86 & 53.87 & 4.26\\
Kimi-K3 & 5,838 & 19,360 & 2 & 23.17 & 19.75 & 20.97 & 65.26 & 0.41 & 52.62 & 2.64\\
Qwen3.7-Max & 6,058 & 19,142 & 0 & 24.04 & 37.11 & 14.58 & 70.35 & 0.76 & 56.90 & 2.94\\
Qwen3.8-Max & 6,093 & 19,107 & 0 & 24.18 & 35.02 & 17.89 & 71.98 & 1.10 & 55.26 & 4.48\\
\bottomrule
\end{tabular}%
\hspace*{\fill}%
\begin{tabular}[t]{@{}lrr@{}}
\multicolumn{3}{c}{\textbf{C. Human verification}}\\[2pt]
\toprule
\multirow{2}{*}[-0.4ex]{Outcome} & \multirow{2}{*}[-0.4ex]{Count} & \multirow{2}{*}[-0.4ex]{\makecell[r]{Share\\(\%)}}\\
\cmidrule[0pt]{3-3}
 & & \\
\midrule
Risk & 1,966 & 85.0\\
Parsing error & 281 & 12.1\\
No risk & 60 & 2.6\\
Rule refinement & 6 & 0.3\\
\bottomrule
\end{tabular}%
\hspace*{\fill}

\end{table*}

\subsection{Model Re-checking and Hierarchical Voting}\label{sec:rechecking}

\noindent\textbf{Re-checking protocol.}
Re-checking tests whether an initial risk finding is supported by the contract and the applicable rule. The risk findings of each of the four screening models are re-checked by Kimi-K3, Qwen3.7-Max, and Qwen3.8-Max, giving 12 screening--re-checking combinations. A re-checker receives the full contract, the rule, the review stance, and the initial finding together with its rationale and quoted passages. It examines the applicability conditions of the rule, the party that bears the relevant obligation, and any exemptions or qualifications elsewhere in the contract, so that the finding is reassessed against the full contract and not only against the passages quoted by the screening model. It returns a decision, a justification grounded in the contract, and an assessment of the initial finding.

The re-checking prompt (Table~\ref{tab:reassessment-prompt}) states that the contract has been signed and is in effect, which holds for every contract in the benchmark. This signed-contract prior asks the re-checker to scrutinize weakly supported alerts more closely, but the prompt also warns that genuine defects may exist and that a finding must not be overturned merely because the contract is in effect. Each re-check ends in one of four outcomes: \emph{risk confirmed}, \emph{no risk upon reassessment}, \emph{indeterminate due to rule ambiguity}, or \emph{risk present but rule can be refined}. The last two still count as risk in voting, and the suggestions attached to them are used for rule refinement.

\noindent\textbf{Re-checking outcomes.} Panel~B of Table~\ref{tab:construction} reports the outcomes of all 12 combinations. The three re-checkers behave very differently. Qwen3.7-Max and Qwen3.8-Max return no risk for more than half of the findings in every combination, whereas Kimi-K3 does so much less often. Kimi-K3 also supplies most of the rule feedback. It assigns far more findings than the other two re-checkers to \emph{risk present but rule can be refined}, and 1.00\%--1.47\% to \emph{indeterminate due to rule ambiguity}, an outcome that the other two return for at most 0.05\% of the findings. Under every re-checker, the findings of Kimi-K3 are overturned least often.

\noindent\textbf{Hierarchical voting.}
Weak-supervision, truth-discovery, and hierarchical crowdsourcing research explicitly models the accuracies and dependencies of heterogeneous labeling sources when combining their outputs~\cite{ratner2017snorkel,bach2019drybell,li2014crh,zheng2017truth,zhang2023hierarchical}. In CRRBench, the 12 screening--re-checking combinations share screening decisions and re-checkers. We therefore aggregate votes hierarchically by screening model rather than treating these combinations as independent votes. Within a combination with valid outputs, an initial no-risk decision stays no risk, and an initial risk decision becomes no risk only if the re-checker returns \emph{no risk upon reassessment}. All other re-checking outcomes count as risk. A screening-model group casts a risk vote if at least two of its three combinations support risk, and a pair is selected for human verification only if at least three of the four groups cast risk votes.

Voting selects 2,313 pairs from 1,041 contracts for human verification. Of these, 1,679 receive risk votes from all four groups and 634 from exactly three. The remaining 22,887 pairs receive default no-risk labels.

\begin{table*}[!t]
\centering
\caption{Prompt for re-checking initial risk findings.}
\label{tab:reassessment-prompt}
\begingroup
\fontsize{9}{10.5}\selectfont
\setlength{\tabcolsep}{5pt}
\setlength{\parindent}{0pt}
\setlength{\parskip}{0.8pt}
\renewcommand{\arraystretch}{1.04}

\begin{tabularx}{\textwidth}{
    @{}>{\raggedright\arraybackslash}X
       >{\raggedright\arraybackslash}X@{}
}
\toprule

\multicolumn{2}{@{}p{\textwidth}@{}}{%
    \textbf{Role and task.}
    Act as a senior contract-reassessment lawyer skilled in identifying
    polysemy, modal expressions, implicit premises, and exemption scope
    in review rules. Reassess a previous reviewer's violation finding.
} \\

\midrule

\textbf{Inputs, perspective, and method}
&
\textbf{Background prior and output}
\\
\addlinespace[2pt]

\textbf{Inputs}\par
Use all initial-model inputs, including the original contract,
plus its risk rationale and quoted source text.\par
\texttt{<contract>\{contract\_text\}</contract>}\par
\texttt{<review\_rule>\{review\_rule\}</review\_rule>}\par
Previous result: Risk\par
Rationale: \texttt{\{initial\_rationale\}}\par
Quoted source text: \texttt{\{initial\_quoted\_text\}}\par
\smallskip
\textbf{Perspective}\par
Reviewed party: \texttt{\{reviewed\_party\}}.
Review from its perspective and ensure the content serves its interests.
If empty, assume an [Organization] affiliate, identified from the
contracting entity or email-domain suffix; if still unidentified,
adopt a neutral perspective.\par
\smallskip
\textbf{Method (internal; do not output the process)}\par
\textbf{1.} Parse the rule's risk conditions, exemptions, polysemy,
unclear modality, and implicit premises.\par
\textbf{2.} Check the \textbf{entire contract}, not only prior quotations,
for omitted exemptions, qualifications, or supplementary provisions.\par
\textbf{3.} Judge independently before comparing with the previous
finding; distinguish factual disagreement from disagreement over
rule interpretation.
&
\textbf{Background prior}\par
The contract is signed and effective. Most alerts are therefore
likely due to reviewer errors or rule-wording problems, though genuine
defects may exist. Apply a \textbf{higher evidentiary threshold}:\par
\textbf{Uphold:} sufficient evidence and no applicable exemption.\par
\textbf{Favor overturning:} weak evidence, an exemption or qualification
in the original text, or ambiguity in the rule.\par
Do not automatically overturn because the contract is effective,
or ignore this prior by reusing the initial-review threshold.\par
\smallskip
\textbf{Output format (strict JSON)}\par
\texttt{\{}\par
\texttt{"}Reassessment conclusion\texttt{"}: \texttt{"}Risk confirmed /
No risk upon reassessment / Indeterminate due to rule ambiguity /
Risk present but rule can be refined\texttt{"},\par
\texttt{"}Rationale\texttt{"}: \texttt{"}One sentence stating the decisive
reason for identifying or rejecting the risk, grounded in a specific
contract provision.\texttt{"},\par
\texttt{"}Assessment of previous reviewer\texttt{"}: \texttt{"}Correct /
Omitted facts / Misinterpreted rule / Incorrect party perspective /
Other (briefly specify)\texttt{"},\par
\texttt{"}Rule refinement suggestion\texttt{"}: \texttt{"}Complete only
for 'Indeterminate due to rule ambiguity' or 'Risk present but rule
can be refined'; otherwise, use an empty string.\texttt{"}\par
\texttt{\}}
\\

\bottomrule
\end{tabularx}
\endgroup
\end{table*}

\subsection{Human Verification}\label{sec:annotation}
Human verification covers the 2,313 candidates selected by hierarchical voting. Given the rule and the review stance, annotators assign each candidate to one of four outcomes: \emph{confirmed risk}, \emph{no risk}, \emph{parsing error}, or \emph{rule refinement needed}. When a parsing error is suspected, annotators consult the original document, so that artifacts of text extraction are not mistaken for defects in the contract itself.

Panel~C of Table~\ref{tab:construction} summarizes the outcomes, and the confirmed risks form the risk labels of the benchmark. In the six rule-refinement cases, human verification finds no risk, so they receive no-risk labels. They are flagged because the wording of the corresponding rules is imprecise, not because the rules fail to identify risks, and they are fed back into rule refinement.

\subsection{Building the Rule-Level Dataset}\label{sec:dataset}
\noindent\textbf{Rule refinement.} Initial screening, re-checking, and human verification all use the original rules. Once human verification is complete, the rules are refined in a single pass to improve their clarity. Feedback-driven prompt optimization uses natural-language critiques to revise task instructions~\cite{pryzant2023protegi}, and recent LLM data systems similarly refine document-processing prompts and synthesize data-quality assertions from revision feedback~\cite{shankar2024spade,shankar2025docetl}. An LLM first consolidates the suggestions from re-checking and human verification that concern the same rule into concrete revision instructions. Using the prompt in Table~\ref{tab:rule-optimization-prompt}, it then combines these instructions with the current rule and its legal background to produce a refined rule specification. Legal professionals review each refined rule before it is adopted. All model evaluation in Section~\ref{sec:experiments} uses the refined rules.

\begin{table*}[!t]
\centering
\caption{Prompt for rule refinement based on review feedback (condensed).}
\label{tab:rule-optimization-prompt}
\begingroup
\fontsize{9}{10.5}\selectfont
\setlength{\tabcolsep}{5pt}
\setlength{\parindent}{0pt}
\setlength{\parskip}{0.8pt}
\renewcommand{\arraystretch}{1.04}

\begin{tabularx}{\textwidth}{
    @{}>{\raggedright\arraybackslash}X
       >{\raggedright\arraybackslash}X@{}
}
\toprule

\multicolumn{2}{@{}p{\textwidth}@{}}{%
    \textbf{Role and task.}
    Act as a contract-review rule refinement expert with extensive
    knowledge of Chinese law. Using the original rule, background
    knowledge, refinement requirements, and special instructions,
    rewrite an ambiguous, error-prone, or incomplete rule into one
    clear, actionable rule with explicit applicability for subsequent
    clause review.
} \\

\midrule

\textbf{Inputs}
&
\textbf{Terminology}
\\
\addlinespace[2pt]

\textbf{Original rule:} \texttt{\{original\_rule\}}\par
Current wording, possibly ambiguous or incomplete.\par
\smallskip
\textbf{Background:} \texttt{\{background\_knowledge\}}\par
Legal basis, business scenarios, common situations, and related
information explaining the rule's intent.\par
\smallskip
\textbf{Special instructions:} \texttt{\{special\_instructions\}}\par
Rule-specific revision requirements; ignore if empty.
&
\textbf{Reviewed party:} the protected party whose perspective
governs review.\par
\textbf{Counterparty:} the other party relative to the reviewed party.\par
Use these terms, not ``our/the other party,'' ``Party A/B,''
``buyer/seller,'' ``principal,'' or ``entrusting/entrusted party.''\par
For three or more parties, extend to ``reviewed party / counterparty A /
counterparty B'' without changing perspective. The downstream prompt,
not the rule, assigns the reviewed party's business identity.
\\

\midrule

\textbf{Refinement requirements (1--6)}
&
\textbf{Refinement requirements (7--11)}
\\
\addlinespace[2pt]

\textbf{1. Integration.} Integrate the review point description and
background knowledge into one complete, self-contained rule,
not separate outputs.\par
\textbf{2. Intent.} Preserve the review objective and legal stance;
refine only wording, applicability, and coverage.\par
\textbf{3. Structure.} Organize by condition or applicable situation;
keep multiple decision points in separate sentences or paragraphs.\par
\textbf{4. Procedure.} Express ordering and dependencies as numbered
steps with decision conditions (e.g., assess B only if A holds).\par
\textbf{5. Abstraction.} Abstract concrete amounts, clause excerpts,
company names, and industry names into concepts or decision conditions;
describe situation types, not instances.\par
\textbf{6. Risk and exemptions.} Separate explicitly labeled
``Risk conditions'' and ``Exemptions'';
state each exemption separately.
&
\textbf{7. Party mapping.} Use abstract roles without fixed business
identities. Infer roles from the rule's intent, not mechanical
substitution; preserve the allocation of rights and obligations.\par
\textbf{8. Decidability.} Use objective, verifiable conditions.
Avoid vague terms (e.g., ``reasonable,'' ``appropriate,'' ``necessary,''
``material''); when needed, give operational criteria (e.g., quantitative
thresholds, reference objects, or assessment dimensions).\par
\textbf{9. Enumeration.} List known situations and decisions first;
use catch-all provisions only when exhaustive enumeration is infeasible.\par
\textbf{10. Priority.} Special instructions override conflicting
general refinement principles.\par
\textbf{11. Actionability.} Enable reviewers or language models to
determine clause compliance directly, without further explanation.
\\

\midrule

\multicolumn{2}{@{}p{\textwidth}@{}}{%
    \textbf{Output.} Output only the revised review rule;
    no explanations, introductory remarks, or descriptions of changes.
} \\

\bottomrule
\end{tabularx}
\endgroup
\end{table*}

\noindent\textbf{Label composition.}
Table~\ref{tab:rule-support} summarizes the reference labels. The risk labels correspond one-to-one to the candidates confirmed as risks in human verification. The no-risk labels comprise the 22,887 pairs not selected for human verification and the other 347 verified candidates, i.e., the parsing-error, no-risk, and rule-refinement cases.

The per-rule label distribution in the same table is strongly long-tailed. Typographical errors, clause numbering, and cross-references together account for 57.73\% of all risk labels, whereas three rules have at most five risk labels each.

\begin{table}[t]
	\centering
	\footnotesize
	\setlength{\tabcolsep}{4pt}
	\renewcommand{\arraystretch}{1.05}
	\caption{Reference labels by rule (1,260 pairs per rule). Share of risks is each rule's share of all risk labels.}
	\label{tab:rule-support}
	\begin{tabular}{@{}lrrr@{}}
		\toprule
		\textbf{Review rule} & \textbf{Risk} & \textbf{No risk} & \textbf{\makecell[r]{Share of\\risks (\%)}} \\
		\midrule
		\makecell[l]{Typographical errors} & 663 & 597 & 33.72 \\
		\makecell[l]{Clause numbering} & 253 & 1,007 & 12.87 \\
		\makecell[l]{Cross-references} & 219 & 1,041 & 11.14 \\
		\makecell[l]{Dispute resolution} & 205 & 1,055 & 10.43 \\
		\makecell[l]{Anti-bribery} & 151 & 1,109 & 7.68 \\
		\makecell[l]{Liability for breach} & 130 & 1,130 & 6.61 \\
		\makecell[l]{Attachment-name consistency} & 78 & 1,182 & 3.97 \\
		\makecell[l]{Party-designation consistency} & 70 & 1,190 & 3.56 \\
		\makecell[l]{Invoice requirements} & 45 & 1,215 & 2.29 \\
		\makecell[l]{Party identification} & 37 & 1,223 & 1.88 \\
		\makecell[l]{Monetary amounts} & 28 & 1,232 & 1.42 \\
		\makecell[l]{Assignment} & 26 & 1,234 & 1.32 \\
		\makecell[l]{Bank account numbers} & 14 & 1,246 & 0.71 \\
		\makecell[l]{Governing law} & 14 & 1,246 & 0.71 \\
		\makecell[l]{Confidentiality} & 13 & 1,247 & 0.66 \\
		\makecell[l]{Force majeure} & 8 & 1,252 & 0.41 \\
		\makecell[l]{Language clause} & 6 & 1,254 & 0.31 \\
		\makecell[l]{Contract effectiveness} & 5 & 1,255 & 0.25 \\
		\makecell[l]{Prohibition of external\\publication} & 1 & 1,259 & 0.05 \\
		\makecell[l]{Currency consistency} & 0 & 1,260 & 0.00 \\
		\midrule
		\textbf{Total (25,200 pairs)} & \textbf{1,966} & \textbf{23,234} & \textbf{100.00} \\
		Share of all pairs (\%) & 7.80 & 92.20 & --- \\
		\bottomrule
	\end{tabular}
\end{table}

\begin{figure}[t]
\centering
\includegraphics[width=\columnwidth]{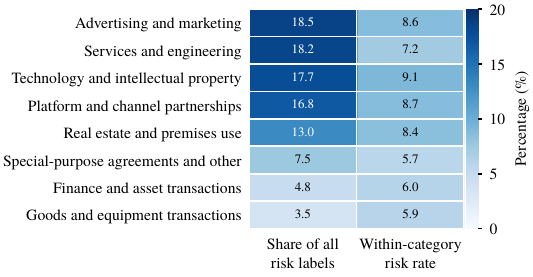}
\caption{Risk labels by contract category. Left: each category's share of all risk labels. Right: the within-category risk rate.}
\label{fig:category-risk}
\end{figure}

\noindent\textbf{Risk distribution across contract categories.}
Fig.~\ref{fig:category-risk} relates the risk labels to the contract categories in Table~\ref{tab:contract-scenario-counts}. Advertising and marketing contributes the largest share of risk labels even though it has fewer contracts than services and engineering, and goods and equipment transactions contributes the smallest share. A category's share of risk labels therefore depends on both its size and its within-category risk rate, i.e., the fraction of its contract--rule pairs that carry a risk label.

\begin{figure*}[t]
\centering
\includegraphics[width=\textwidth]{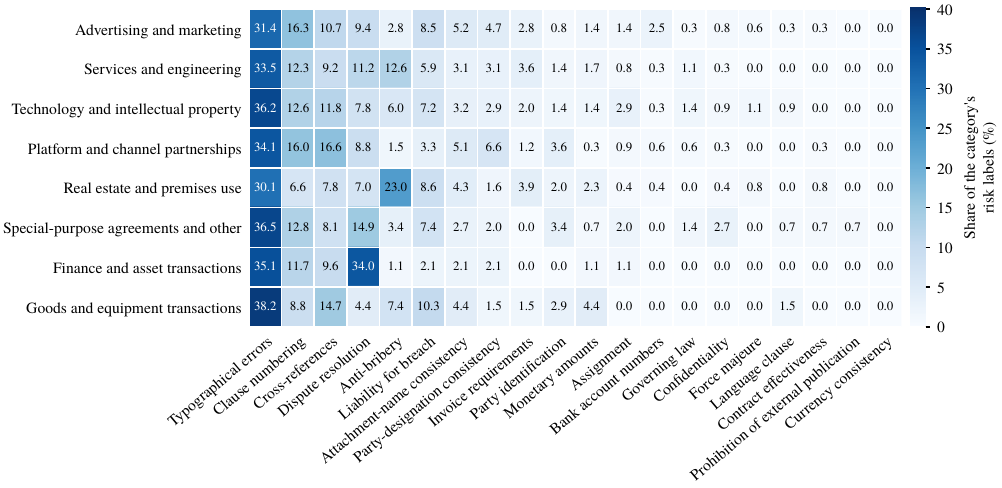}
\caption{Distribution of each contract category's risk labels across the review rules (row-normalized).}
\label{fig:rule-category-risk}
\end{figure*}

\noindent\textbf{Rule--category risk distribution.}
Fig.~\ref{fig:rule-category-risk} shows how the risk labels of each contract category are distributed across the rules. Typographical errors account for a large share of the risk labels in every category. Beyond this common component, some rules concentrate in particular categories, for example dispute resolution in finance and asset transactions and anti-bribery in real estate and premises use. Because the rule composition differs across categories, any category-level aggregate of model performance would partly reflect these compositional differences.

\section{Experiments and Results}\label{sec:experiments}

After describing the experimental setup and evaluation protocol, this section validates the reference labels (RQ1) and then evaluates LLMs on \modelname{} (RQ2--RQ5):
\begin{itemize}[leftmargin=*,itemsep=1pt,topsep=2pt]
\item \textbf{RQ1 (label reliability and pipeline efficiency):} How reliable are the reference labels, and how much human effort does the construction pipeline require?
\item \textbf{RQ2 (overall performance):} How well do LLMs detect rule-level risks overall?
\item \textbf{RQ3 (where models fail):} On which rules do models fail, and does any single model lead on every rule?
\item \textbf{RQ4 (sensitivity to rule wording):} How does rule refinement change model performance?
\item \textbf{RQ5 (error patterns and case studies):} Which error patterns underlie false alerts?
\end{itemize}

\subsection{Experimental Setup}
\label{sec:experiment-setting}

\noindent\textbf{Evaluation data.}
All models are evaluated on the 25,200 contract--rule pairs of \modelname{}, and the main comparison uses the same refined rule specifications, review stances, and reference labels for every model.

\noindent\textbf{Models and implementation details.} We evaluate eight LLMs through the Alibaba Cloud Bailian API: Qwen3.8-27B \cite{qwen38}, Qwen3.7-Max \cite{qwen37_max}, Qwen3.8-Max \cite{qwen38}, Qwen3.8-Flash \cite{qwen38}, Kimi-K3 \cite{kimi_k3}, GLM-5.2 \cite{glm52}, MiniMax-M2.5 \cite{minimax_m25}, and DeepSeek-V4-Pro \cite{deepseek_v4_pro}. All models use their default configurations, with two exceptions. MiniMax-M2.5 is run with \texttt{enable\_thinking=True}, and Kimi-K3, which has no \texttt{enable\_thinking} parameter, is run with \texttt{temperature=1} and \texttt{reasoning\_effort="low"}.

\noindent\textbf{Overlap with construction.} Four of the evaluated models (GLM-5.2, Kimi-K3, Qwen3.7-Max, and Qwen3.8-Max) also served as screening models during construction, and the latter three also served as re-checkers. Since every risk label comes from a pair flagged by at least three of these four models, the reference labels may favor them. RQ2 therefore compares them with the four models that took no part in construction.

\noindent\textbf{Token usage.} Rule-level review requires 20 calls per contract, one for each rule. For Qwen3.7-Max, a call consumes 5,649 tokens on average (5,352 input and 297 output tokens), so input accounts for about 95\% of the usage. Per contract, the total usage is strongly right-skewed, with a mean of 112,975 tokens, a median of 79,146, and a 95th percentile of 289,765, underscoring the need for cost-effective batching, semantic operator optimization, and task cascading in production deployments~\cite{fan2024batcher,patel2025lotus,shankar2026cascades}.

\subsection{Evaluation Protocol}
\label{sec:evaluation-protocol}

\noindent\textbf{Evaluation unit and reference labels.}
For each contract--rule pair $(C,r,s)$, quantitative evaluation compares the predicted decision $\hat y$ with the reference label $y$, and the generated summaries and quotations are used only for qualitative analysis. Because human verification covers only part of the evaluation set, risk recall is measured relative to the risks surfaced by the construction pipeline.

\noindent\textbf{Metrics and aggregation.}
Precision-recall analysis is a particularly informative metric when positive instances are rare\cite{he2009imbalanced}. Therefore, risk precision, recall, and F1 are utilised as the primary metrics to characterise false alerts and missed risks. With risk as the positive class, let $TP$, $FP$, and $FN$ denote the numbers of true positives, false positives, and false negatives. The metrics are defined as follows:

\begin{equation}
  \begin{gathered}
  P=\frac{TP}{TP+FP},\qquad
  R=\frac{TP}{TP+FN},\\
  F_1=\frac{2TP}{2TP+FP+FN}.
  \end{gathered}
\end{equation}

Overall scores are micro-averaged: the confusion-matrix counts are pooled over all 25,200 pairs instead of averaging per-rule scores. Per-rule scores are computed on the 1,260 pairs of each rule and should be read together with the number of risk labels of that rule. Currency consistency has no risk label, so its risk recall is undefined, and we report its per-rule risk F1 as N/A. We also report precision, recall, and F1 for the no-risk class, as well as accuracy $(TP+TN)/N$, where $TN$ is the number of true negatives and $N$ is the number of evaluated pairs.

\subsection{RQ1: Label Reliability and Pipeline Efficiency}\label{sec:rq1}
Since every risk label is confirmed by human verification, the main uncertainty about label reliability lies in the no-risk labels that are assigned without human verification.

\noindent\textbf{Verification of no-risk labels.}
Because all 1,260 contracts were executed after legal review, risks are expected to be rare. Even so, most no-risk labels are assigned by default. The 22,887 pairs not selected by hierarchical voting receive no-risk labels without any human verification during construction. In line with recent efforts to audit benchmark ground-truth labels~\cite{zhou2026salus}, we randomly sample 200 of them for additional human verification. The fraction of sampled pairs confirmed as risks estimates the miss rate of the default no-risk labels. None of the 200 sampled pairs is confirmed as a risk.

\noindent\textbf{Pipeline efficiency.} Human verification covers 2,313 of the 25,200 pairs (9.18\%), and 1,966 of these candidates (85.0\%) are confirmed as risks. Verifying the risk findings of a single screening model instead would mean examining 5,838--6,093 pairs, 2.5--2.6 times as many as the candidate set, and verifying every pair would mean examining 10.9 times as many. On the model side, construction issues 100,800 screening calls (four models on 25,200 pairs) and 72,129 re-checking calls (three re-checkers on the 24,043 initial risk findings of the four screening models). For reference, a call of the same form as a screening call consumes 5,649 tokens on average with Qwen3.7-Max in our evaluation.

\subsection{RQ2: Overall Performance}\label{sec:rq2}

Table~\ref{tab:model_metric} reports the results of the eight models on all 25,200 pairs. Kimi-K3 achieves the highest risk F1 (59.00\%). Six of the eight models reach a risk recall above 80\%, but risk precision is below 50\% for every model, so more than half of the risk predictions of each model are false positives with respect to the reference labels. Because the contracts were executed after legal review, each of these false alerts would send a legal reviewer back to a contract that has already been accepted in practice.

No-risk pairs make up 92.20\% of the evaluation set, so a trivial classifier that always predicts no risk would reach 92.20\% accuracy with zero risk recall. The best model accuracy, about 90\%, is below this baseline. Accuracy alone therefore says little about risk detection and must be read together with risk precision, recall, and F1.

\begin{table}[t]
  \centering
  \caption{Overall performance of the eight models (\%).}
  \label{tab:model_metric}
  \footnotesize
  \setlength{\tabcolsep}{3.5pt}
  \begin{tabular}{@{}lrrrrrrr@{}}
    \toprule
     & \multicolumn{3}{c}{Risk} & \multicolumn{3}{c}{No risk} & \\
    \cmidrule(lr){2-4}\cmidrule(lr){5-7}
    Model & P & R & F1 & P & R & F1 & Acc. \\
    \midrule
    Kimi-K3 & 43.49 & 91.71 & 59.00 & 99.23 & 89.92 & 94.34 & 90.06 \\
    Qwen3.8-Flash & 41.65 & 91.20 & 57.18 & 99.17 & 89.19 & 93.92 & 89.35 \\
    Qwen3.8-Max & 40.16 & 88.45 & 55.24 & 98.91 & 88.85 & 93.61 & 88.82 \\
    Qwen3.7-Max & 40.22 & 87.49 & 55.10 & 98.82 & 88.99 & 93.65 & 88.88 \\
    Qwen3.8-27B & 42.45 & 77.16 & 54.77 & 97.92 & 91.15 & 94.41 & 90.06 \\
    GLM-5.2 & 36.71 & 83.72 & 51.04 & 98.46 & 87.79 & 92.81 & 87.47 \\
    DeepSeek-V4-Pro & 26.13 & 89.47 & 40.45 & 98.88 & 78.60 & 87.58 & 79.44 \\
    MiniMax-M2.5 & 28.62 & 66.58 & 40.03 & 96.81 & 85.95 & 91.06 & 84.44 \\
    \bottomrule
  \end{tabular}
\end{table}

\noindent\textbf{Models used in construction.} The four construction models do not uniformly outperform the others. Qwen3.8-Flash, which took no part in construction, ranks second with a risk F1 of 57.18\%, only 1.82 percentage points below Kimi-K3, and its risk recall (91.20\%) is close to the highest. The construction models reach risk F1 scores of 51.04\%--59.00\% and the other four models 40.03\%--57.18\%, with the two lowest-ranked models, DeepSeek-V4-Pro and MiniMax-M2.5, in the latter group. 

\subsection{RQ3: Where Models Fail}\label{sec:rq3}
Aggregate scores hide how performance varies across rules.

\begin{figure*}[t]
\centering
\includegraphics[width=\textwidth]{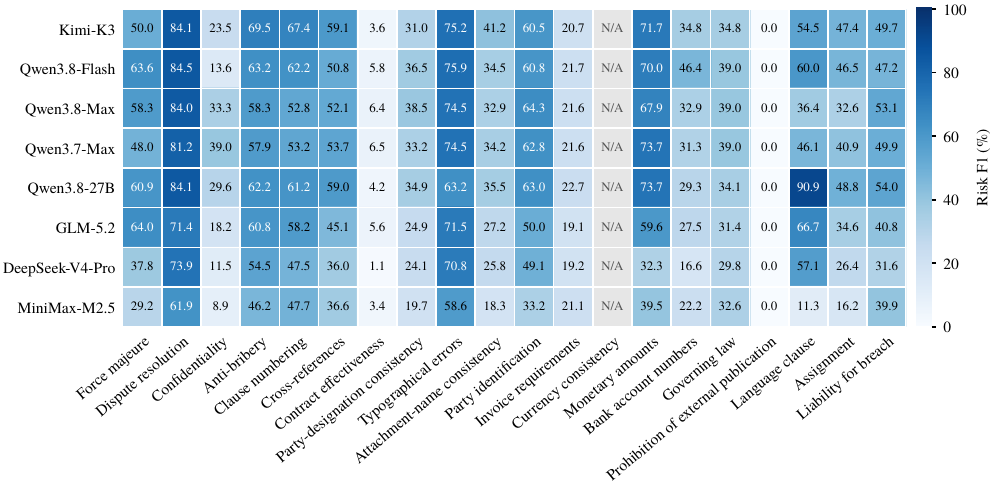}
\caption{Risk F1 (\%) of the eight models on the 20 rules. Currency consistency has no risk label, so its F1 is undefined (N/A).}
\label{fig:per-rule-f1}
\end{figure*}

\noindent\textbf{Per-rule variation.}
Fig.~\ref{fig:per-rule-f1} shows the risk F1 of every model on every rule, and each row spans a wide range. Even Kimi-K3, the model with the highest overall risk F1, reaches 84.10\% on dispute resolution, 75.16\% on typographical errors, and 69.48\% on anti-bribery, but only 20.74\% on invoice requirements and 3.61\% on contract effectiveness. On contract effectiveness, which has five risk labels, it predicts 161 risks, and only three of them are correct. The highest aggregate score can thus coexist with severe over-alerting on individual rules.

\begin{table}[t]
\centering
\footnotesize
\setlength{\tabcolsep}{3.5pt}
\caption{Performance with the original and refined rules (\%).}
\label{tab:model_perf_compare}
\begin{tabular}{@{}lrrrrrrr@{}}
\toprule
 & \multicolumn{3}{c}{Risk} & \multicolumn{3}{c}{No risk} & \\
\cmidrule(lr){2-4}\cmidrule(lr){5-7}
Rules & P & R & F1 & P & R & F1 & Acc. \\
\midrule
  \multicolumn{8}{@{}l}{\textbf{Kimi-K3}} \\
  Original & 33.16 & 98.52 & 49.62 & 99.85 & 83.20 & 90.77 & 84.39 \\
  Refined & 43.49 & 91.71 & 59.00 & 99.23 & 89.92 & 94.34 & 90.06 \\
  \multicolumn{8}{@{}l}{\textbf{Qwen3.8-27B}} \\
  Original & 34.56 & 85.86 & 49.28 & 98.63 & 86.24 & 92.02 & 86.21 \\
  Refined & 42.45 & 77.16 & 54.77 & 97.92 & 91.15 & 94.41 & 90.06 \\
  \multicolumn{8}{@{}l}{\textbf{Qwen3.8-Max}} \\
  Original & 32.01 & 98.17 & 48.27 & 99.81 & 82.35 & 90.25 & 83.59 \\
  Refined & 40.16 & 88.45 & 55.24 & 98.91 & 88.85 & 93.61 & 88.82 \\
  \multicolumn{8}{@{}l}{\textbf{Qwen3.7-Max}} \\
  Original & 31.46 & 94.76 & 47.24 & 99.47 & 82.53 & 90.21 & 83.49 \\
  Refined & 40.22 & 87.49 & 55.10 & 98.82 & 88.99 & 93.65 & 88.88 \\
  \multicolumn{8}{@{}l}{\textbf{Qwen3.8-Flash}} \\
  Original & 31.06 & 98.47 & 47.22 & 99.84 & 81.50 & 89.74 & 82.83 \\
  Refined & 41.65 & 91.20 & 57.18 & 99.17 & 89.19 & 93.92 & 89.35 \\
  \multicolumn{8}{@{}l}{\textbf{GLM-5.2}} \\
  Original & 24.79 & 95.52 & 39.37 & 99.50 & 75.48 & 85.84 & 77.04 \\
  Refined & 36.71 & 83.72 & 51.04 & 98.46 & 87.79 & 92.81 & 87.47 \\
  \multicolumn{8}{@{}l}{\textbf{MiniMax-M2.5}} \\
  Original & 23.40 & 79.70 & 36.18 & 97.84 & 77.92 & 86.76 & 78.06 \\
  Refined & 28.62 & 66.58 & 40.03 & 96.81 & 85.95 & 91.06 & 84.44 \\
  \multicolumn{8}{@{}l}{\textbf{DeepSeek-V4-Pro}} \\
  Original & 21.63 & 93.79 & 35.15 & 99.27 & 71.24 & 82.95 & 73.00 \\
  Refined & 26.13 & 89.47 & 40.45 & 98.88 & 78.60 & 87.58 & 79.44 \\
\bottomrule
\end{tabular}
\end{table}

\noindent\textbf{Model strengths and shared weaknesses.}
Fig.~\ref{fig:per-rule-f1} also shows that no single model leads on every rule and that the aggregate ranking does not hold rule by rule. Kimi-K3 achieves the highest F1 on four rules, three of which check consistency across the full text: clause numbering (67.39\%), cross-references (59.10\%), and attachment-name consistency (41.21\%). All three require aligning mentions of the same object at different positions in a contract. Qwen3.8-27B ranks below Kimi-K3 overall (54.77\% vs.\ 59.00\%) but achieves the highest F1 on liability for breach (54.05\%) and assignment (48.78\%, vs.\ 47.37\% for Kimi-K3). Both rules concern the allocation of rights and obligations and require comparing what each party owes. Its lower overall rank stems mainly from typographical errors, a rule that alone accounts for about one third of the 1,966 risk labels. Qwen3.8-27B recalls only 58.22\% of the 663 risk labels of this rule, whereas Kimi-K3 recalls 96.53\%. Rankings on rules with few risk labels, such as contract effectiveness (five) and the language clause (six), are also unlikely to be stable. Other weaknesses are shared by all models. Across the eight models, F1 ranges from 19.11\% to 22.69\% on invoice requirements and from 1.14\% to 6.45\% on contract effectiveness, so these low scores are not confined to the lowest-ranked models.

\noindent\textbf{Per-rule model selection.} Six of the eight models achieve the highest risk F1 on at least one rule. Per-rule results therefore provide a basis for selecting the best-performing model for each review rule, instead of relying on the aggregate ranking alone, echoing recent work on fine-grained ability discovery and cost-effective LLM selection for classification workloads~\cite{chen2024hitsndiffs,huang2025thriftllm}. On the current benchmark, for example, Kimi-K3 is the better choice for consistency checks across the contract, and Qwen3.8-27B for rules on rights and obligations. The margins, however, are often small. On 11 of the 18 rules with at least five risk labels, the top two models differ by less than two percentage points in risk F1. Choosing the best model for each rule would raise the pooled risk F1 from 59.00\% to at most 61.59\%.

\begin{figure*}[t]
\centering
\includegraphics[width=\textwidth]{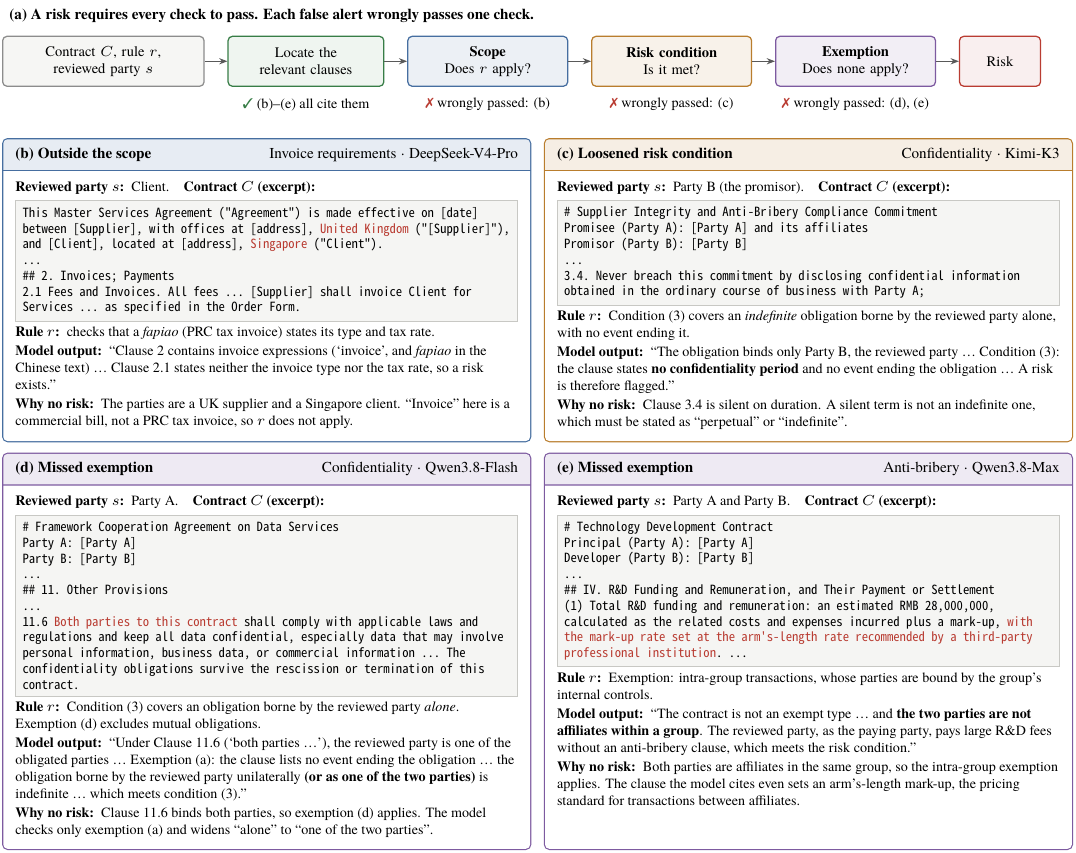}
\caption{Four false alerts from the evaluation, each on a pair whose reference label was verified by humans as no risk. (a) A risk requires that the rule apply, that a risk condition be met, and that no exemption apply. (b)--(e) Party names are anonymized, and highlighted text marks the decisive evidence.}
\label{fig:rq5-cases}
\end{figure*}

\subsection{RQ4: Sensitivity to Rule Wording}\label{sec:rq4}

Prior work shows that LLM performance can vary substantially across meaning-preserving prompt formats \cite{sclar2024formatspread}, and that iterative prompt revisions can expose implicit data-quality requirements in LLM pipelines~\cite{shankar2024spade}. Here, we examine changes to review-rule specifications rather than formatting alone.

Table~\ref{tab:model_perf_compare} compares the eight models evaluated with the original and the refined rules against the same reference labels. With the refined rules, all eight models gain risk precision and F1 but lose risk recall, and the F1 gains range from 3.85 to 11.67 percentage points. The same pattern holds for the four models that took no part in construction, so it is not confined to the models used in construction. Relative to the reference labels, refinement suppresses many false alerts at the cost of some true risks.

\subsection{RQ5: Error Patterns and Case Studies}
\label{sec:rq5}

RQ2 shows that every model has a risk precision below 50\%. Fig.~\ref{fig:rq5-cases} examines where such false alerts arise, using representative false alerts whose reference labels were verified by humans as no risk. In all four cases, the model cites the clause that decides the case, so the error occurs when the rule is applied, not when the clause is located (Fig.~\ref{fig:rq5-cases}(a)). Each error concerns one component of the structured rule defined in Section~\ref{sec:rule-task}. DeepSeek-V4-Pro applies the invoice rule to a cross-border agreement in which ``invoice'' refers to a commercial bill, a case outside the scope of the rule (Fig.~\ref{fig:rq5-cases}(b)). Kimi-K3, the model with the highest risk F1, loosens a risk condition by treating an unstated confidentiality period as an indefinite one (Fig.~\ref{fig:rq5-cases}(c)). The other two models miss an exemption. Qwen3.8-Flash applies a condition on obligations borne by the reviewed party alone to a confidentiality obligation shared by both parties, a case that the rule explicitly exempts (Fig.~\ref{fig:rq5-cases}(d)). Qwen3.8-Max asserts that the parties are not affiliates and so misses the intra-group exemption, although both parties belong to the same group and the clause it cites sets the mark-up by the arm's-length principle (Fig.~\ref{fig:rq5-cases}(e)). These cases suggest that the difficulty of rule-conditioned review lies in judging scope, risk conditions, and exemptions, which clause-level benchmarks such as CUAD~\cite{cuad} and ContractNLI~\cite{contractnli} do not test. They also suggest that review rules should state their scope, risk conditions, and exemptions explicitly.

\subsection{Discussion}
\label{sec:dis}

\modelname{} shows that contract-review models should be evaluated at the rule level rather than by a single aggregate score. Different models exhibit complementary strengths across review requirements, and rule-specific results reveal weaknesses that overall scores may conceal. These results provide practical guidance for selecting models for particular review rules.

The structured rules also make model errors interpretable. Models often retrieve decisive clauses but misapply the rule's scope, risk conditions, or exemptions. Mapping these failures to explicit rule components connects incorrect predictions to concrete review requirements and enables targeted analysis beyond model ranking. The refinement experiment further shows that rule specification affects the balance between false alerts and missed risks, making rule formulation an important dimension of contract-review evaluation and improvement.

\modelname{} is derived from one enterprise setting and a fixed set of review rules. Evaluating its transferability across organizations, contract domains, and rule formulations remains an important direction for future work.
\section{Conclusion}\label{sec:conclusion}

We presented \modelname{}, a benchmark that evaluates, rule by rule, whether LLMs correctly apply structured review rules to real executed contracts. It pairs 1,260 contracts with 20 rules into 25,200 contract--rule pairs, whose labels come from a model-assisted pipeline that confines human verification to 9.18\% of the pairs. Our evaluation of eight LLMs shows that all of them over-alert, that their performance differs widely across rules, which can guide the choice of model for each rule, that some weaknesses are shared by all models, and that performance is highly sensitive to the rule specification. Reliable rule-conditioned contract review thus remains an open problem for current LLMs.





\bibliographystyle{IEEEtran}
\bibliography{references}

@IEEEtranBSTCTL{IEEEexample:BSTcontrol,
  CTLuse_forced_etal       = "yes",
  CTLmax_names_forced_etal = "6",
  CTLnames_show_etal       = "1",
  CTLdash_repeated_names   = "no"
}

@inproceedings{legalbert,
  author    = {I. Chalkidis and M. Fergadiotis and P. Malakasiotis and N. Aletras and I. Androutsopoulos},
  title     = {{LEGAL-BERT}: The Muppets Straight Out of Law School},
  booktitle = {Findings Assoc. Comput. Linguist. ({EMNLP})},
  pages     = {2898--2904},
  year      = {2020}
}

@inproceedings{lawllm,
  author    = {S. Yue and others},
  title     = {{LawLLM}: Intelligent Legal System with Legal Reasoning and Verifiable Retrieval},
  booktitle = {Proc. 29th Int. Conf. Database Syst. Adv. Appl. ({DASFAA})},
  pages     = {304--321},
  year      = {2024}
}

@inproceedings{saullm,
  author    = {P. Colombo and others},
  title     = {{SaulLM-54B} \& {SaulLM-141B}: Scaling Up Domain Adaptation for the Legal Domain},
  booktitle = {Adv. Neural Inf. Process. Syst. ({NeurIPS})},
  volume    = {37},
  pages     = {129672--129695},
  year      = {2024}
}

@inproceedings{law,
  author    = {W. Watson and others},
  title     = {{LAW}: Legal Agentic Workflows for Custody and Fund Services Contracts},
  booktitle = {Proc. 31st Int. Conf. Comput. Linguist. ({COLING}), Ind. Track},
  pages     = {583--594},
  year      = {2025}
}

@inproceedings{pakton,
  author    = {P. Raptopoulos and G. Filandrianos and M. Lymperaiou and G. Stamou},
  title     = {{PAKTON}: A Multi-Agent Framework for Question Answering in Long Legal Agreements},
  booktitle = {Proc. Conf. Empir. Methods Nat. Lang. Process. ({EMNLP})},
  pages     = {7948--7984},
  year      = {2025}
}

@inproceedings{rcbsf,
  author    = {S. Xu and Y. Wang and X. Jia and Z. Wu and K. Liu and A. X. Dong},
  title     = {{RCBSF}: A Multi-Agent Framework for Automated Contract Revision via {Stackelberg} Game},
  booktitle = {Findings Assoc. Comput. Linguist. ({ACL})},
  pages     = {18728--18756},
  year      = {2026}
}

@inproceedings{cuad,
  author    = {D. Hendrycks and C. Burns and A. Chen and S. Ball},
  title     = {{CUAD}: An Expert-Annotated {NLP} Dataset for Legal Contract Review},
  booktitle = {Proc. Neural Inf. Process. Syst. Track Datasets Benchmarks ({NeurIPS})},
  volume    = {1},
  year      = {2021}
}

@inproceedings{contractnli,
  author    = {Y. Koreeda and C. D. Manning},
  title     = {{ContractNLI}: A Dataset for Document-Level Natural Language Inference for Contracts},
  booktitle = {Findings Assoc. Comput. Linguist. ({EMNLP})},
  pages     = {1907--1919},
  year      = {2021}
}

@inproceedings{maud,
  author    = {S. H. Wang and others},
  title     = {{MAUD}: An Expert-Annotated Legal {NLP} Dataset for Merger Agreement Understanding},
  booktitle = {Proc. Conf. Empir. Methods Nat. Lang. Process. ({EMNLP})},
  pages     = {16369--16382},
  year      = {2023}
}

@inproceedings{contracteval,
  author    = {S. Liu and Z. Li and R. Ma and H. Zhao and M. Du},
  title     = {{ContractEval}: Benchmarking {LLMs} for Clause-Level Legal Risk Identification in Commercial Contracts},
  booktitle = {Proc. Nat. Legal Lang. Process. Workshop ({NLLP})},
  pages     = {291},
  year      = {2025}
}

@inproceedings{provbench,
  author    = {X. Shen and others},
  title     = {{ProvBench}: A Benchmark of Legal Provision Recommendation for Contract Auto-Reviewing},
  booktitle = {Proc. 63rd Annu. Meet. Assoc. Comput. Linguist. ({ACL})},
  pages     = {6240--6254},
  year      = {2025}
}

@article{contractscrub,
  author  = {Y. Bang and K. Fielding and B. Oliver and B. Birke and N. Seedat and A. M. Bean},
  title   = {{ContractScrub}: A Benchmark for Final Review of Legal Contracts},
  journal = {arXiv preprint arXiv:2608.20204},
  year    = {2026}
}

@inproceedings{acord,
  author    = {S. H. Wang and others},
  title     = {{ACORD}: An Expert-Annotated Retrieval Dataset for Legal Contract Drafting},
  booktitle = {Proc. 63rd Annu. Meet. Assoc. Comput. Linguist. ({ACL})},
  pages     = {24739--24762},
  year      = {2025}
}

@misc{redlinebench,
  author       = {{Crosby Legal} and {micro1}},
  title        = {{RedlineBench}: A Benchmark for {AI} Contract Redlining},
  howpublished = {Benchmark dataset},
  year         = {2026}
}

@misc{harveylab,
  author       = {N. Grupen and G. Pereyra and J. Pereyra},
  title        = {Extending {Harvey's Legal Agent Bench} to In-House Contracting},
  howpublished = {Harvey AI},
  month        = jun,
  year         = {2026}
}

@article{lostmiddle,
  author  = {N. F. Liu and others},
  title   = {Lost in the Middle: How Language Models Use Long Contexts},
  journal = {Trans. Assoc. Comput. Linguist.},
  volume  = {12},
  pages   = {157--173},
  year    = {2024}
}

@inproceedings{annollm,
  author    = {X. He and others},
  title     = {{AnnoLLM}: Making Large Language Models to Be Better Crowdsourced Annotators},
  booktitle = {Proc. Conf. North Amer. Chapter Assoc. Comput. Linguist.: Hum. Lang. Technol. ({NAACL-HLT}), Ind. Track},
  pages     = {165--190},
  year      = {2024}
}

@inproceedings{humanloop,
  author    = {H. Schroeder and D. Roy and J. Kabbara},
  title     = {Just Put a Human in the Loop? {Investigating} {LLM}-Assisted Annotation for Subjective Tasks},
  booktitle = {Findings Assoc. Comput. Linguist. ({ACL})},
  pages     = {25771--25795},
  year      = {2025}
}

@inproceedings{judgebias,
  author    = {G. H. Chen and S. Chen and Z. Liu and F. Jiang and B. Wang},
  title     = {Humans or {LLMs} as the Judge? {A} Study on Judgement Bias},
  booktitle = {Proc. Conf. Empir. Methods Nat. Lang. Process. ({EMNLP})},
  pages     = {8301--8327},
  year      = {2024}
}

@misc{qwen38,
  author = {{Qwen Team}},
  title  = {{Qwen3.8-Max}: A New Bar for Coding and Cowork},
  month  = aug,
  year   = {2026},
  url    = {https://qwen.ai/blog?id=qwen3.8}
}

@article{qwen37_max,
  author  = {{Qwen Team}},
  title   = {{Qwen3} Technical Report},
  journal = {arXiv preprint arXiv:2505.09388},
  year    = {2025}
}

@article{kimi_k3,
  author  = {{Kimi Team}},
  title   = {{Kimi} {K3}: Open Frontier Intelligence},
  journal = {arXiv preprint arXiv:2607.24653},
  year    = {2026}
}

@article{glm52,
  author  = {{GLM}},
  title   = {{GLM-5}: From Vibe Coding to Agentic Engineering},
  journal = {arXiv preprint arXiv:2602.15763},
  year    = {2026}
}

@article{minimax_m25,
  author  = {{MiniMax}},
  title   = {The {MiniMax-M2} Series: Mini Activations Unleashing Max Real-World Intelligence},
  journal = {arXiv preprint arXiv:2605.26494},
  year    = {2026}
}

@misc{deepseek_v4_pro,
  author = {{DeepSeek-AI}},
  title  = {{DeepSeek-V4}: Towards Highly Efficient Million-Token Context Intelligence},
  year   = {2026}
}

@inproceedings{guha2023legalbench,
  author    = {Neel Guha and Julian Nyarko and Daniel E. Ho and Christopher R{\'{e}} and Adam Chilton and K. Aditya and Alex Chohlas-Wood and Austin Peters and Brandon Waldon and Daniel N. Rockmore and Diego Zambrano and Dmitry Talisman and Enam Hoque and Faiz Surani and Frank Fagan and Galit Sarfaty and Gregory M. Dickinson and Haggai Porat and Jason Hegland and Jessica Wu and Joe Nudell and Joel Niklaus and John J. Nay and Jonathan H. Choi and Kevin Tobia and Margaret Hagan and Megan Ma and Michael A. Livermore and Nikon Rasumov-Rahe and Nils Holzenberger and Noam Kolt and Peter Henderson and Sean Rehaag and Sharad Goel and Shang Gao and Spencer Williams and Sunny Gandhi and Tom Zur and Varun Iyer and Zehua Li},
  title     = {{LegalBench}: A Collaboratively Built Benchmark for Measuring Legal Reasoning in Large Language Models},
  booktitle = {Adv. Neural Inf. Process. Syst. ({NeurIPS})},
  volume    = {36},
  year      = {2023}
}

@inproceedings{fei2024lawbench,
  author    = {Zhiwei Fei and Xiaoyu Shen and Dawei Zhu and Fengzhe Zhou and Zhuo Han and Alan Huang and Songyang Zhang and Kai Chen and Zhixin Yin and Zongwen Shen and Jidong Ge and Vincent Ng},
  title     = {{LawBench}: Benchmarking Legal Knowledge of Large Language Models},
  booktitle = {Proc. Conf. Empir. Methods Nat. Lang. Process. ({EMNLP})},
  pages     = {7933--7962},
  year      = {2024}
}

@inproceedings{madaan2023selfrefine,
  author    = {Aman Madaan and Niket Tandon and Prakhar Gupta and Skyler Hallinan and Luyu Gao and Sarah Wiegreffe and Uri Alon and Nouha Dziri and Shrimai Prabhumoye and Yiming Yang and Shashank Gupta and Bodhisattwa Prasad Majumder and Katherine Hermann and Sean Welleck and Amir Yazdanbakhsh and Peter Clark},
  title     = {{Self-Refine}: Iterative Refinement with Self-Feedback},
  booktitle = {Adv. Neural Inf. Process. Syst. ({NeurIPS})},
  volume    = {36},
  year      = {2023}
}

@inproceedings{huang2024selfcorrect,
  author    = {Jie Huang and Xinyun Chen and Swaroop Mishra and Huaixiu Steven Zheng and Adams Wei Yu and Xinying Song and Denny Zhou},
  title     = {Large Language Models Cannot Self-Correct Reasoning Yet},
  booktitle = {Proc. 12th Int. Conf. Learn. Represent. ({ICLR})},
  year      = {2024}
}

@inproceedings{pryzant2023protegi,
  author    = {Reid Pryzant and Dan Iter and Jerry Li and Yin Tat Lee and Chenguang Zhu and Michael Zeng},
  title     = {Automatic Prompt Optimization with `Gradient Descent' and Beam Search},
  booktitle = {Proc. Conf. Empir. Methods Nat. Lang. Process. ({EMNLP})},
  pages     = {7957--7968},
  year      = {2023}
}

@inproceedings{sclar2024formatspread,
  author    = {Melanie Sclar and Yejin Choi and Yulia Tsvetkov and Alane Suhr},
  title     = {Quantifying Language Models' Sensitivity to Spurious Features in Prompt Design or: How {I} Learned to Start Worrying About Prompt Formatting},
  booktitle = {Proc. 12th Int. Conf. Learn. Represent. ({ICLR})},
  year      = {2024}
}

@inproceedings{chalkidis2022lexglue,
  author    = {Ilias Chalkidis and Abhik Jana and Dirk Hartung and Bommarito, II, Michael J. and Ion Androutsopoulos and Daniel Martin Katz and Nikolaos Aletras},
  title     = {{LexGLUE}: A Benchmark Dataset for Legal Language Understanding in {English}},
  booktitle = {Proc. 60th Annu. Meet. Assoc. Comput. Linguist. ({ACL})},
  pages     = {4310--4330},
  year      = {2022}
}

@inproceedings{jiang2024followbench,
  author    = {Yuxin Jiang and Yufei Wang and Xingshan Zeng and Wanjun Zhong and Liangyou Li and Fei Mi and Lifeng Shang and Xin Jiang and Qun Liu and Wei Wang},
  title     = {{FollowBench}: A Multi-Level Fine-Grained Constraints Following Benchmark for Large Language Models},
  booktitle = {Proc. 62nd Annu. Meet. Assoc. Comput. Linguist. ({ACL})},
  pages     = {4667--4688},
  year      = {2024}
}

@article{liang2023helm,
  author  = {Percy Liang and Rishi Bommasani and Tony Lee and Dimitris Tsipras and Dilara Soylu and Michihiro Yasunaga and Yian Zhang and Deepak Narayanan and Yuhuai Wu and Ananya Kumar and Benjamin Newman and Binhang Yuan and Bobby Yan and Ce Zhang and Christian Cosgrove and Christopher D. Manning and Christopher R{\'{e}} and Diana Acosta-Navas and Drew A. Hudson and Eric Zelikman and Esin Durmus and Faisal Ladhak and Frieda Rong and Hongyu Ren and Huaxiu Yao and Jue Wang and Keshav Santhanam and Laurel J. Orr and Lucia Zheng and Mert Y{\"{u}}ksekg{\"{o}}n{\"{u}}l and Mirac Suzgun and Nathan Kim and Neel Guha and Niladri S. Chatterji and Omar Khattab and Peter Henderson and Qian Huang and Ryan Chi and Sang Michael Xie and Shibani Santurkar and Surya Ganguli and Tatsunori Hashimoto and Thomas Icard and Tianyi Zhang and Vishrav Chaudhary and William Wang and Xuechen Li and Yifan Mai and Yuhui Zhang and Yuta Koreeda},
  title   = {Holistic Evaluation of Language Models},
  journal = {Trans. Mach. Learn. Res.},
  year    = {2023}
}

@article{ratner2017snorkel,
  author  = {Alexander Ratner and Stephen H. Bach and Henry R. Ehrenberg and Jason Alan Fries and Sen Wu and Christopher R{\'{e}}},
  title   = {{Snorkel}: Rapid Training Data Creation with Weak Supervision},
  journal = {Proc. {VLDB} Endow.},
  volume  = {11},
  number  = {3},
  pages   = {269--282},
  year    = {2017}
}

@inproceedings{lin2025zendb,
  author    = {Yiming Lin and Madelon Hulsebos and Ruiying Ma and Shreya Shankar and Sepanta Zeighami and Aditya G. Parameswaran and Eugene Wu},
  title     = {Querying Templatized Document Collections with Large Language Models},
  booktitle = {Proc. 41st {IEEE} Int. Conf. Data Eng. ({ICDE})},
  pages     = {2422--2435},
  year      = {2025}
}

@inproceedings{ni2025zeroed,
  author    = {Wei Ni and Kaihang Zhang and Xiaoye Miao and Xiangyu Zhao and Yangyang Wu and Yaoshu Wang and Jianwei Yin},
  title     = {{ZeroED}: Hybrid Zero-Shot Error Detection Through Large Language Model Reasoning},
  booktitle = {Proc. 41st {IEEE} Int. Conf. Data Eng. ({ICDE})},
  year      = {2025}
}

@inproceedings{fan2024batcher,
  author    = {Meihao Fan and Xiaoyue Han and Ju Fan and Chengliang Chai and Nan Tang and Guoliang Li and Xiaoyong Du},
  title     = {Cost-Effective In-Context Learning for Entity Resolution: A Design Space Exploration},
  booktitle = {Proc. 40th {IEEE} Int. Conf. Data Eng. ({ICDE})},
  pages     = {3696--3709},
  year      = {2024}
}

@inproceedings{chen2024hitsndiffs,
  author    = {Zixuan Chen and Subhodeep Mitra and R. Ravi and Wolfgang Gatterbauer},
  title     = {{HITSnDIFFs}: From Truth Discovery to Ability Discovery by Recovering Matrices with the Consecutive Ones Property},
  booktitle = {Proc. 40th {IEEE} Int. Conf. Data Eng. ({ICDE})},
  pages     = {235--248},
  year      = {2024}
}

@inproceedings{zhang2023hierarchical,
  author    = {Haodi Zhang and Wenxi Huang and Zhenhan Su and Junyang Chen and Di Jiang and Lixin Fan and Chen Zhang and Defu Lian and Kaishun Wu},
  title     = {Hierarchical Crowdsourcing for Data Labeling with Heterogeneous Crowd},
  booktitle = {Proc. 39th {IEEE} Int. Conf. Data Eng. ({ICDE})},
  pages     = {1140--1152},
  year      = {2023}
}

@article{shankar2026cascades,
  author  = {Shreya Shankar and Sepanta Zeighami and Aditya G. Parameswaran},
  title   = {Task Cascades for Efficient Unstructured Data Processing},
  journal = {Proc. {ACM} Manage. Data},
  year    = {2026}
}

@article{zhou2026salus,
  author  = {Shiyuan Zhou and Ashwin Gerard Colaco and Sainyam Galhotra and Sharad Mehrotra},
  title   = {{SALUS}: Automated Auditing of {NL-to-SQL} Benchmarks},
  journal = {Proc. {ACM} Manage. Data},
  year    = {2026}
}

@inproceedings{bach2019drybell,
  author    = {Stephen H. Bach and Daniel Rodriguez and Yintao Liu and Chong Luo and Haidong Shao and Cassandra Xia and Souvik Sen and Alexander Ratner and Braden Hancock and Houman Alborzi and Rahul Kuchhal and Christopher R{\'{e}} and Rob Malkin},
  title     = {{Snorkel DryBell}: A Case Study in Deploying Weak Supervision at Industrial Scale},
  booktitle = {Proc. {ACM} {SIGMOD} Int. Conf. Manage. Data},
  pages     = {362--375},
  year      = {2019}
}

@inproceedings{mahdavi2019raha,
  author    = {Mohammad Mahdavi and Ziawasch Abedjan and Raul Castro Fernandez and Samuel Madden and Mourad Ouzzani and Michael Stonebraker and Nan Tang},
  title     = {{Raha}: A Configuration-Free Error Detection System},
  booktitle = {Proc. {ACM} {SIGMOD} Int. Conf. Manage. Data},
  pages     = {865--882},
  year      = {2019}
}

@inproceedings{li2014crh,
  author    = {Qi Li and Yaliang Li and Jing Gao and Bo Zhao and Wei Fan and Jiawei Han},
  title     = {Resolving Conflicts in Heterogeneous Data by Truth Discovery and Source Reliability Estimation},
  booktitle = {Proc. {ACM} {SIGMOD} Int. Conf. Manage. Data},
  pages     = {1187--1198},
  year      = {2014}
}

@article{shankar2025docetl,
  author  = {Shreya Shankar and Tristan Chambers and Tarak Shah and Aditya G. Parameswaran and Eugene Wu},
  title   = {{DocETL}: Agentic Query Rewriting and Evaluation for Complex Document Processing},
  journal = {Proc. {VLDB} Endow.},
  volume  = {18},
  number  = {9},
  pages   = {3035--3048},
  year    = {2025}
}

@article{patel2025lotus,
  author  = {Liana Patel and Siddharth Jha and Melissa Pan and Harshit Gupta and Parth Asawa and Carlos Guestrin and Matei Zaharia},
  title   = {Semantic Operators and Their Optimization: Enabling {LLM}-Based Data Processing with Accuracy Guarantees in {LOTUS}},
  journal = {Proc. {VLDB} Endow.},
  volume  = {18},
  number  = {11},
  pages   = {4171--4184},
  year    = {2025}
}

@article{huang2025thriftllm,
  author  = {Keke Huang and Yimin Shi and Dujian Ding and Yifei Li and Yang Fei and Laks V. S. Lakshmanan and Xiaokui Xiao},
  title   = {{ThriftLLM}: On Cost-Effective Selection of Large Language Models for Classification Queries},
  journal = {Proc. {VLDB} Endow.},
  volume  = {18},
  number  = {11},
  pages   = {4410--4423},
  year    = {2025}
}

@article{shankar2024spade,
  author  = {Shreya Shankar and Haotian Li and Parth Asawa and Madelon Hulsebos and Yiming Lin and J. D. Zamfirescu-Pereira and Harrison Chase and Will Fu-Hinthorn and Aditya G. Parameswaran and Eugene Wu},
  title   = {{SPADE}: Synthesizing Data Quality Assertions for Large Language Model Pipelines},
  journal = {Proc. {VLDB} Endow.},
  volume  = {17},
  number  = {12},
  pages   = {4173--4186},
  year    = {2024}
}

@article{arora2023evaporate,
  author  = {Simran Arora and Brandon Yang and Sabri Eyuboglu and Avanika Narayan and Andrew Hojel and Immanuel Trummer and Christopher R{\'{e}}},
  title   = {Language Models Enable Simple Systems for Generating Structured Views of Heterogeneous Data Lakes},
  journal = {Proc. {VLDB} Endow.},
  volume  = {17},
  number  = {2},
  pages   = {92--105},
  year    = {2023}
}

@article{narayan2022wrangle,
  author  = {Avanika Narayan and Ines Chami and Laurel Orr and Christopher R{\'{e}}},
  title   = {Can Foundation Models Wrangle Your Data?},
  journal = {Proc. {VLDB} Endow.},
  volume  = {16},
  number  = {4},
  pages   = {738--746},
  year    = {2022}
}

@article{zheng2017truth,
  author  = {Yudian Zheng and Guoliang Li and Yuanbing Li and Caihua Shan and Reynold Cheng},
  title   = {Truth Inference in Crowdsourcing: Is the Problem Solved?},
  journal = {Proc. {VLDB} Endow.},
  volume  = {10},
  number  = {5},
  pages   = {541--552},
  year    = {2017}
}

@article{yue2024circumstance,
  author  = {Linan Yue and Qi Liu and Binbin Jin and Han Wu and Yanqing An},
  title   = {A Circumstance-Aware Neural Framework for Explainable Legal Judgment Prediction},
  journal = {{IEEE} Trans. Knowl. Data Eng.},
  volume  = {36},
  number  = {11},
  pages   = {5453--5467},
  month   = nov,
  year    = {2024}
}

@article{sun2024legalmatch,
  author  = {Zhongxiang Sun and Weijie Yu and Zihua Si and Jun Xu and Zhenhua Dong and Xu Chen and Hongteng Xu and Ji-Rong Wen},
  title   = {Explainable Legal Case Matching via Graph Optimal Transport},
  journal = {{IEEE} Trans. Knowl. Data Eng.},
  volume  = {36},
  number  = {6},
  pages   = {2461--2475},
  month   = jun,
  year    = {2024}
}

@article{li2016crowdsourced,
  author  = {Guoliang Li and Jiannan Wang and Yudian Zheng and Michael J. Franklin},
  title   = {Crowdsourced Data Management: A Survey},
  journal = {{IEEE} Trans. Knowl. Data Eng.},
  volume  = {28},
  number  = {9},
  pages   = {2296--2319},
  month   = sep,
  year    = {2016}
}

@article{he2009imbalanced,
  author  = {Haibo He and Edwardo A. Garcia},
  title   = {Learning from Imbalanced Data},
  journal = {{IEEE} Trans. Knowl. Data Eng.},
  volume  = {21},
  number  = {9},
  pages   = {1263--1284},
  month   = sep,
  year    = {2009}
}

\end{document}